\pdfoutput=1
\documentclass[10pt, logo, twocolumn, copyright]{nv}

\usepackage{graphicx}
\usepackage{fontawesome5}
\definecolor{nvidiagreen}{HTML}{76B900}

\usepackage{amsmath}
\usepackage{amssymb}
\usepackage{mathtools}
\usepackage{amsthm}
\usepackage{multirow}
\usepackage{algorithm}
\usepackage{algpseudocode}
\usepackage{url}            %
\usepackage{booktabs}       %
\usepackage{amsfonts}       %
\usepackage{nicefrac}       %
\usepackage{microtype}      %
\usepackage{xcolor}         %
\usepackage{mathtools}
\usepackage{listings}

\usepackage{xcolor}
\definecolor{pearDark}{RGB}{34,139,34}  
\definecolor{mygreen}{RGB}{34,139,34}
\definecolor{mylightblue}{RGB}{0,162,230}
\definecolor{deepyellow}{RGB}{255,215,0}
\definecolor{nvgreen}{RGB}{118, 185, 0}
\definecolor{tblborder}{HTML}{64748B}
\definecolor{tblrule}{HTML}{CBD5E1}
\definecolor{tblhead}{HTML}{EEF2F7}
\definecolor{tblzebra}{HTML}{F8FAFC}
\definecolor{rowhi}{HTML}{ECF6E5}
\definecolor{hdrgray}{HTML}{EEF2F7}
\definecolor{tblink}{HTML}{1E293B}
\definecolor{tblsub}{HTML}{475569}
\definecolor{tblmuted}{HTML}{94A3B8}
\definecolor{stgblue}{HTML}{E8F1FB}
\definecolor{stgblueink}{HTML}{1E4E79}
\definecolor{stggreen}{HTML}{ECF6E5}
\definecolor{stggreenink}{HTML}{25631B}
\definecolor{stgpurple}{HTML}{F1ECFA}
\definecolor{stgpurpleink}{HTML}{4C3B78}

\newcommand{\na}{\textcolor{tblmuted}{\text{--}}}
\newcommand{\goodnum}[1]{\textcolor[HTML]{1F6E2C}{\textbf{#1}}}
\newcommand{\domtxt}[1]{\textcolor{tblsub}{#1}}

\DeclareRobustCommand{\yes}{%
  \tikz[baseline=-0.52ex]{%
    \fill[color={rgb,255:red,46;green,125;blue,50}] (0,0) circle (4.1pt);
    \draw[white, line width=0.95pt, line cap=round, line join=round] (-1.8pt,-0.1pt) -- (-0.5pt,-1.4pt) -- (1.9pt,1.3pt);
  }%
}
\definecolor{noMarkFill}{RGB}{226,232,240}
\definecolor{noMarkInk}{RGB}{115,128,148}
\DeclareRobustCommand{\no}{%
  \tikz[baseline=-0.52ex]{%
    \fill[noMarkFill] (0,0) circle (4.1pt);
    \draw[noMarkInk, line width=0.85pt, line cap=round] (-1.45pt,-1.45pt) -- (1.45pt,1.45pt) (-1.45pt,1.45pt) -- (1.45pt,-1.45pt);
  }%
}

\usepackage{colortbl}
\usepackage{tcolorbox}
\newtcolorbox{nvtablebox}{%
  colback=white,
  colframe=tblborder,
  boxrule=0.55pt,
  arc=2.5pt,
  left=4pt,
  right=4pt,
  top=3.5pt,
  bottom=3.5pt,
  boxsep=0pt,
  before upper={\setlength{\aboverulesep}{0pt}\setlength{\belowrulesep}{0pt}\renewcommand{\arraystretch}{1.36}\arrayrulecolor{tblrule}},
  after upper={\arrayrulecolor{black}}
}

\usepackage{xspace}

\usepackage{tikz}
\usetikzlibrary{arrows.meta,positioning,fit,calc}

\usepackage{mdframed}
\usepackage{color}
\usepackage{xcolor}
\usepackage[utf8]{inputenc} 
\usepackage[T1]{fontenc}    

\usepackage{amsfonts}       
\usepackage{nicefrac}       
\usepackage{microtype}      
\usepackage{multirow}
\usepackage{multicol}
\usepackage{tabto}
\usepackage{xspace}
\usepackage{amsmath}
\usepackage{adjustbox}
\usepackage{enumitem}
\usepackage{wrapfig}
\usepackage{times}
\usepackage{verbatim}
\usepackage{amssymb}
\usepackage{mathtools}
\usepackage{caption}
\usepackage{subcaption}
\usepackage{array}
\usepackage{colortbl}
\usepackage{booktabs}
\usepackage{bbm}
\usepackage{makecell}
\usepackage{float}
\usepackage{siunitx}
\usepackage{pifont}
\usepackage{marvosym}
\usepackage{listings}
\usepackage{pdflscape}
\usepackage{footmisc}
\usepackage{url}
\usepackage{tabularx}
\usepackage{arydshln}
\usepackage{hhline}
\usepackage{diagbox}
\usepackage{tcolorbox}
\usepackage[nameinlink]{cleveref}
\usepackage{hyperref}
\usepackage[square,sort,comma,numbers]{natbib} 
\usepackage{fp} 
\usepackage{authblk}
\usepackage{xspace}
\usepackage{xcolor}         
\usepackage{stfloats}
\definecolor{DeepRed}{RGB}{150,20,20}

\crefname{section}{Sec.}{Sec.}
\crefname{proposition}{Proposition.}{Proposition.}
\crefname{equation}{Eq.}{Eqs.}
\crefname{figure}{Fig.}{Figs.}
\crefname{table}{Tab.}{Tabs.}
\crefname{algorithm}{Algorithm}{Algorithms}
\crefname{appendix}{Appendix}{Appendices}
\Crefname{thm}{Thm}{Thm}
\definecolor{codebg}{RGB}{245, 245, 245}
\definecolor{keywordcolor}{RGB}{0, 0, 153}
\definecolor{commentcolor}{RGB}{34, 139, 34}
\definecolor{stringcolor}{RGB}{163, 21, 21}
\definecolor{numbercolor}{RGB}{128, 128, 128}

\DeclareRobustCommand{\nanolize}{\textbf{\em nanolize}}
\title{\nanolize{} Code with Agents}

\runningtitle{\nanolize{} Code with Agents}

\author{NVIDIA Research Efficient AI Team and Singapore Lab}

\fancypagestyle{uploadfirst}[firststyle]{%
  \fancyfoot[L]{\footerfont
    \hyperlink{paper-contributors}{Contributors} are listed before the references.\\
    \copyrightext}}

\begin{abstract}\small
\textbf{Abstract:} Modern open-source libraries accumulate years of optional features, compatibility layers and scattered abstractions, and agent-written code accelerates this growth. This bloat raises cognitive load, leading directly to higher token costs for coding agents to understand, modify and run code. Simply compressing line counts does not remove this structural clutter. We present \nanolize{}, which rewrites software repositories across diverse domains and programming languages into compact implementations that preserve the behavior of all or selected features and cut downstream token cost. \nanolize{} separates rewriting from verification. An agent rewrites the repository from scratch using a behavioral specification of the original. Tests and baseline outputs on the original repository are strengthened and frozen as behavior checks before testing any new code, verifying that the rewrite preserves the selected behavior. Across nine open-source repositories, including Detectron2, a well-known, large-scale computer vision framework, \nanolize{} reduces code size measured in tokens by 45.3\% on average while passing all 715 frozen behavior checks. On 14 additional repositories, \nanolize{} cuts code size by 58.8\% on average and passes all 603 frozen checks across seven languages, including C, C++, Rust and Go. On separate downstream Detectron2 understanding tasks, agents use 36.5\% fewer tokens with the rewrite than with the original.
\end{abstract}

\newsavebox{\uploadteaserbox}
\newcommand{\uploadteasergraphic}{%
  \sbox{\uploadteaserbox}{\includegraphics[width=\textwidth]{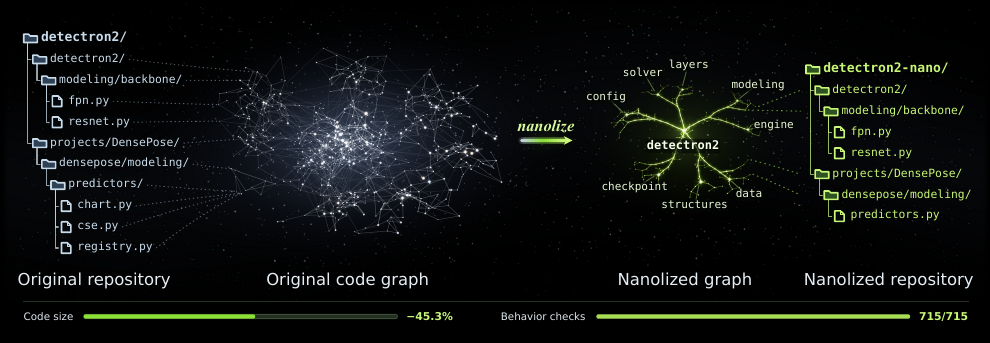}}%
  \begin{tikzpicture}[inner sep=0pt,outer sep=0pt,baseline=0pt]
    \node[anchor=south west] (frame) at (0,0) {\phantom{\usebox{\uploadteaserbox}}};
    \foreach \ring in {0,...,56}{%
      \pgfmathsetlengthmacro{\inset}{7.5pt*\ring/56}
      \pgfmathsetlengthmacro{\radius}{17pt-\inset}
      \pgfmathsetmacro{\ink}{100*(\ring/56)^2*(3-2*\ring/56)}
      \fill[black!\ink,rounded corners=\radius]
        ([xshift=\inset,yshift=\inset]frame.south west) rectangle
        ([xshift=-\inset,yshift=-\inset]frame.north east);
    }
    \begin{scope}
      \clip[rounded corners=9.5pt] ([shift={(7.5pt,7.5pt)}]frame.south west)
        rectangle ([shift={(-7.5pt,-7.5pt)}]frame.north east);
      \node at (frame.center) {\scalebox{0.97}{\usebox{\uploadteaserbox}}};
    \end{scope}
  \end{tikzpicture}%
}
\newcommand{\nvteaserfigure}{%
  \begin{center}
    \uploadteasergraphic
    \vskip -2pt%
    \captionof{figure}{\textbf{\nanolize{} code with agents}, illustrated with Detectron2.
    Selected features and their dependencies glow green as other nodes fade. Their behavioral specifications guide the rewrite.
    Nine full-repository rewrites averaged 45.3\% fewer source and configuration tokens (excluding whitelisted files) and passed all 715 frozen behavior checks (\cref{tab:goal_mode_parallel}).
    }\label{fig:teaser}
  \end{center}%
}

\makeatletter
\renewcommand{\maketitle}{%
  \twocolumn[%
  \begin{adjustwidth}{0pt}{24pt}
    \begin{center}
      {\titlefont \@title\par}%
      \vskip11pt
      {\@author\par}%
      \vskip7pt
      {\small\bfseries\hypersetup{urlcolor=stggreenink}%
        \href{https://github.com/NVlabs/nanolize}{{\normalfont\footnotesize\faGithub}\hspace{0.35em}GitHub Code}\qquad
        \href{https://nvlabs.github.io/nanolize/}{{\normalfont\footnotesize\faGlobe}\hspace{0.35em}Project Page}\par}%
      \vskip12pt%
    \end{center}
  \end{adjustwidth}
  \abscontent
  \nvteaserfigure
  \vskip10pt%
  ]%
  \thispagestyle{uploadfirst}%
  \markboth{\@runningtitle}{\@runningtitle}%
}
\makeatother

\begin{document}
\maketitle

\section{Introduction}\label{sec:intro}

As coding agents take on more software tasks, repositories already layered with years of optional features, compatibility layers and scattered abstractions grow faster than ever. This bloat raises the cognitive load of understanding, modifying and running code, slowing developers and directly raising token costs for coding agents~\cite{jimenez2024swebench,yang2024sweagent,wang2025openhands}. Yet simply compressing code into fewer lines does not lower this cognitive load; the codebase needs clearer module structure and fewer unnecessary dependencies. To this end, we present \nanolize{}, which rewrites a bloated repository into a compact \emph{nano} repository (\cref{fig:teaser}), removing redundant structure while preserving either full-repository behavior or only selected features and their required dependencies.

\begin{figure*}[t]
\centering
\includegraphics[width=\linewidth]{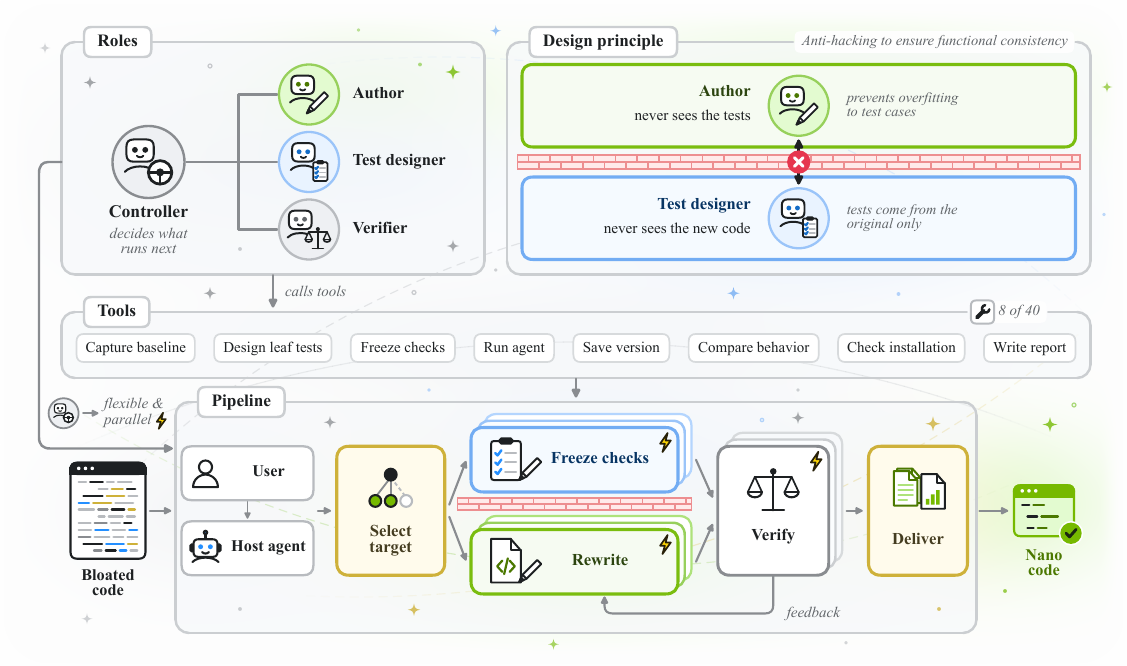}
\caption{\textbf{Overview of \nanolize{}.} \textbf{Top:} four roles and the core design principle, anti-hacking to ensure functional consistency. A firewall keeps the author from seeing any tests and the test designer from seeing any new code. \textbf{Middle:} roles act by calling forty self-checking tools. \textbf{Bottom:} the controller drives a flexible and parallel five-stage pipeline from a bloated repository to a nano repository, freezing behavior checks and rewriting code in parallel on opposite sides of the firewall while feeding verification results back for repair.}
\label{fig:overview}
\end{figure*}

Achieving such structural reduction requires rethinking how codebases are simplified. Editing an existing codebase in place leaves its file layout and legacy abstractions intact, giving little room to shrink. \nanolize{} does not modify the codebase in place. Instead, it rebuilds the repository from scratch in a fresh workspace. 
The rebuild follows a \emph{behavioral specification} of the public interfaces callers rely on, retaining only essential comments and documentation. Ensuring the rebuilt code matches this specification requires tests.
Yet writing code directly against tests invites shortcuts—such as overfitting to test cases, weakening checks, or copying the original code. Preventing these shortcuts is essential for producing a high-quality, faithful rewrite.
\nanolize{} addresses this through the principle of \emph{anti-hacking to ensure functional consistency} (\cref{fig:overview}, top), enforced by a firewall between writing and checking roles. Across this boundary, a \emph{test designer} strengthens and freezes behavior checks on the original repository without ever seeing new code, an \emph{author} agent writes new code without ever seeing test files, and deterministic \emph{verifier} code rather than a model decides what passes.

After an interactive \emph{host agent} maps the repository's capabilities and the user selects the target features, a top-level \emph{controller} drives the remaining workflow by calling forty modular tools (\cref{fig:overview}, middle and bottom). Dedicated tools validate and expand original tests to freeze the behavior checks and baseline, run the author in fresh workspaces to write or merge versions, check new code against the frozen checks and track code size, and generate the delivery report. By calling these tools as needed, the controller sends failure summaries without exposing test code to guide repairs, rolls back or combines saved versions, and delivers the nano repository without relaxing any frozen check.

We evaluate \nanolize{} across 23 open-source repositories in seven programming languages, from a TOML parser to \mbox{Detectron2} (\cref{tab:goal_mode_parallel,tab:more-repositories}). Across nine controlled full-repository rewrites, every rewrite is smaller than its original, reducing code size measured in tokens by 36.0\% to 59.2\% (45.3\% mean) with all 715 frozen behavior checks passing (\cref{tab:goal_mode_parallel}). Across 14 additional multi-language repositories, code size falls by 58.8\% on average with all 603 frozen behavior checks passing (\cref{tab:more-repositories}). We also compare coding agents on the original and rewritten versions of Detectron2. On downstream tasks, agents using the rewrite spend 36.5\% fewer tokens predicting outputs and 35.1\% fewer running the project end to end (\cref{sec:eval_tasks}).

\section{Method}\label{sec:method}

\nanolize{} rewrites a bloated repository into a nano repository that preserves the selected behavior and lowers comprehension effort and agent token cost. Large reductions require rewriting from scratch rather than patching code in place, which in turn requires separating code rewriting from test design so agents cannot game the evaluation. \Cref{sec:task} defines the problem setup, user target selection and oversight (\cref{fig:human}), and \cref{sec:framework} presents the roles, tools and five-stage pipeline (\cref{fig:overview}). \Cref{sec:firewall,sec:checks} explain the anti-hacking firewall, freezing behavior checks and verification (\cref{fig:firewall}), followed by specification-driven rewriting from scratch (\cref{sec:rewrite}, \cref{fig:rewrite}) and optional parallel execution (\cref{sec:parallel}, \cref{fig:parallel}).

\subsection{Problem Setup, Target Selection, and Oversight}\label{sec:task}\label{sec:human}

\begin{figure*}[!t]
\centering
\includegraphics[width=\linewidth]{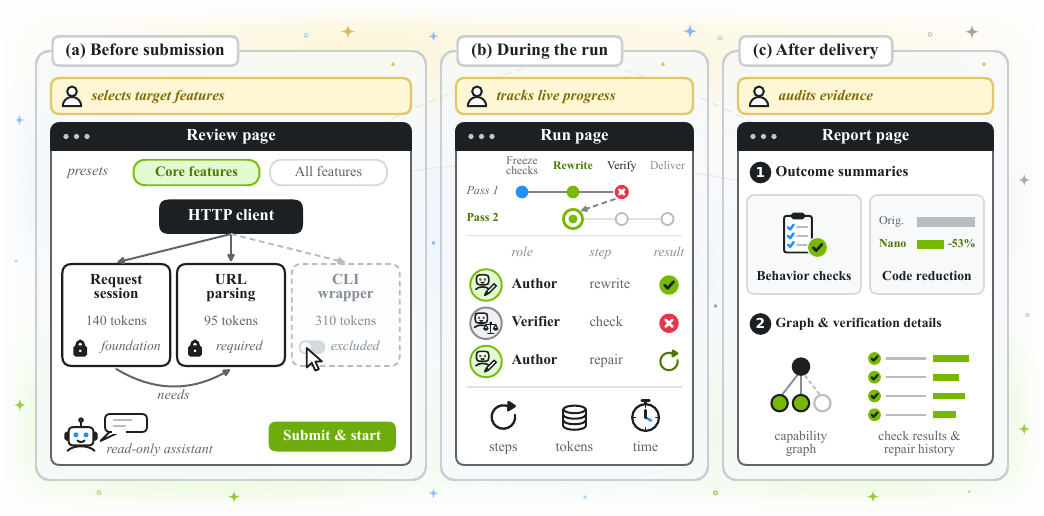}
\caption{\textbf{Target selection and human oversight across three pages.} (a) On the review page, the user starts from the agent-recommended preset (\emph{Core features}) or \emph{All features}, toggles optional capabilities while foundations and required dependencies stay locked, optionally consults a read-only assistant, and clicks \emph{Submit \& start}. (b) On the run page, the user tracks live progress across stages and repair passes (\emph{Pass 1}, \emph{Pass 2}), active roles, steps, tokens and time. (c) The report page summarizes behavior checks and code reduction above the capability graph, check results and repair history.}
\label{fig:human}
\end{figure*}

\nanolize{} takes an original repository, its tests and the target features the user selects. Depending on whether the user keeps all capabilities or a subset, it returns a full-repository or feature-selected rewrite and a verification report.

The deterministic \emph{verifier} requires the rewrite to install cleanly in a fresh environment and pass all retained behavioral tests, which are fixed on the original repository before any new code is tested. When optional performance checking is enabled, speed checks are frozen and verified alongside behavior, with unresolved slowdowns flagged as explicit verification gaps instead of behavior failures. Code size, measured in tokens, serves as a soft objective secondary to behavioral correctness.

Only the user knows which optional features a project needs, and repository-scale runs take time and tokens. \nanolize{} therefore provides three web pages for target selection and run oversight (\cref{fig:human}). Before a run, the \emph{review page} (\cref{fig:human}a) shows the repository's capability graph, per-feature token counts and dependency requirements prepared by the host agent; starting from the recommended \emph{Core features} preset or \emph{All features}, the user selects which optional capabilities to keep while foundational and required dependencies remain locked. During execution, the \emph{run page} (\cref{fig:human}b) monitors pipeline progress, repair passes and resource usage in real time. After delivery, the \emph{report page} (\cref{fig:human}c) shows behavior verification, code reduction, per-capability check results and repair history.

\subsection{Roles, Tools, and the Flexible Pipeline}\label{sec:framework}

Four core roles run the workflow (\cref{fig:overview}, top left). The \emph{controller} is the top-level scheduling agent that decides what runs next without reading source code or judging check outcomes. It coordinates three roles: the \emph{author}, an agent that writes and repairs the new code; the \emph{test designer}, an agent that adds public-interface tests where coverage is missing; and the \emph{verifier}, deterministic code that executes checks, tracks code size and packages delivery.

The roles act through forty modular tools, one per operation (\cref{fig:overview}, middle), each enforcing its own prerequisites so required steps cannot be skipped. Routine stages advance automatically in a default order, while the controller chooses the next tool at decision points.

The five-stage pipeline (\cref{fig:overview}, bottom) begins with an interactive \emph{host agent}, which statically indexes the repository's symbol and call structure, organizes its features into a tree called the \emph{capability graph}, and prepares the behavioral specification. In \textbf{Select target}, the user chooses the desired capabilities on this graph to launch the run.

Two stages run concurrently on opposite sides of the firewall. In \textbf{Freeze checks}, \nanolize{} validates existing tests on the original repository, has the test designer fill coverage gaps, records a stable baseline and freezes the behavior checks. In \textbf{Rewrite}, the author builds the new implementation from the behavioral specification in a fresh workspace.

\begin{figure*}[!t]
\centering
\includegraphics[width=\linewidth]{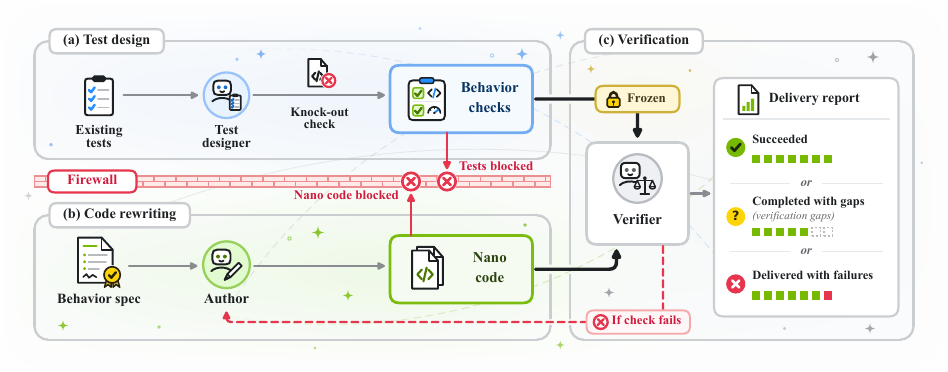}
\caption{\textbf{Test design, code rewriting, and verification across the anti-hacking firewall.} (a) \emph{Test design} combines existing tests with newly written public-interface tests and filters them via feature-disabling knock-out checks to freeze the \emph{behavior checks}. (b) \emph{Code rewriting} builds \emph{nano code} from the behavioral specification across a central firewall that blocks tests from reaching the author and nano code from reaching the test designer. (c) \emph{Verification} runs the frozen behavior checks against the nano code, summarizes any failures without test code, and issues a delivery report stating whether the run \emph{Succeeded}, \emph{Completed with gaps} (such as unverified or flaky original checks) or \emph{Delivered with failures}.}
\label{fig:firewall}
\end{figure*}

Once both stages finish, \textbf{Verify} runs the frozen behavior checks on each saved version and records its code size. Failed checks return to \textbf{Rewrite} as \emph{failure summaries} without test code to guide repair. Finally, \textbf{Deliver} outputs the selected nano repository and its verification report.

Tool-level control makes this pipeline both flexible and parallel (\cref{fig:overview}, left link). Once the first full check completes, the controller steers repair and delivery: it can run targeted check subsets for rapid diagnosis, roll back to an earlier version, merge disjoint file changes across saved versions, or explore alternative fixes in separate workspaces. Beyond running \textbf{Freeze checks} and \textbf{Rewrite} in parallel, \nanolize{} executes independent test-design, verification and module-rewriting tasks concurrently by default, and offers an optional parallel mode that further accelerates check freezing, authoring and repair (\cref{sec:parallel}).

\subsection{Anti-Hacking Firewall and Safeguards}\label{sec:firewall}

To uphold \emph{anti-hacking to ensure functional consistency}, \nanolize{} isolates code writing from checking behind a strict firewall (\cref{fig:overview}, top right). Without this boundary, shortcuts are easier than genuine simplification: test designers could tailor tests to bugs in the new code, authors could hard-code visible test cases, and the controller could weaken editable checks to pass.

\Cref{fig:firewall}a,b illustrates how each role's view is restricted. In test design (\cref{fig:firewall}a), the test designer reads the original code, existing tests and capability specifications, never the new code. In code rewriting (\cref{fig:firewall}b), the author works from the behavioral specification in an empty workspace with all test files and commit history blocked; the controller sees neither source code nor tests. Because prose specifications cannot capture every subtle edge case or type detail, the author is granted read-only reference access to the original production source of the targeted capabilities and their dependencies, while copying, importing or executing original code is prohibited.

\begin{figure*}[!t]
\centering
\includegraphics[width=\linewidth]{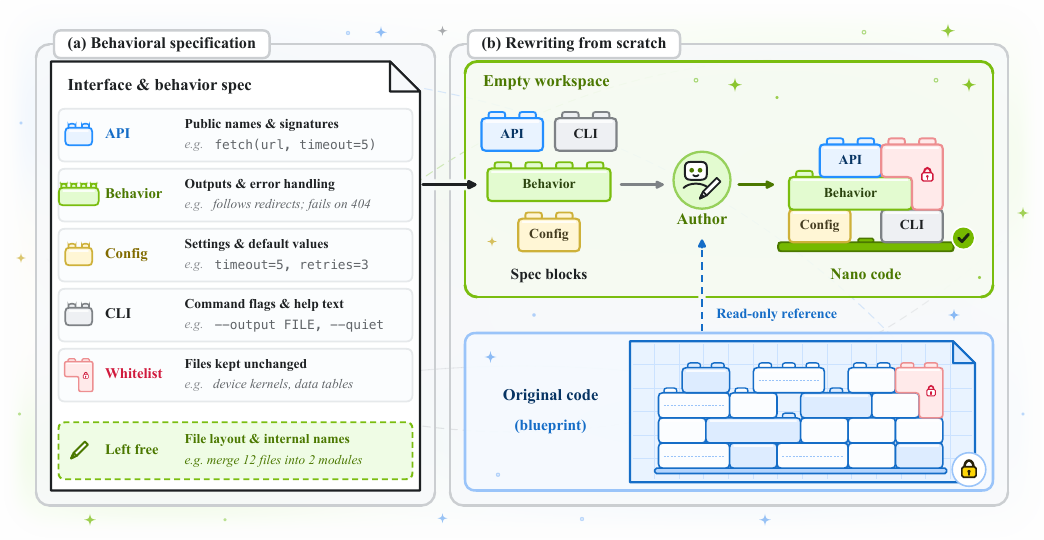}
\caption{\textbf{Specification-driven rewriting from scratch.} (a) The behavioral specification defines five components (\emph{API}, \emph{Behavior}, \emph{Config}, \emph{CLI} and \emph{whitelisted files} such as device kernels and data tables) while leaving internal file layout and helper names free. (b) In an empty workspace, the author builds \emph{Nano code} from specification blocks (\emph{Spec blocks}), consulting module-specific files from the \emph{Original code} only as a read-only blueprint for open details, while whitelisted blocks pass directly into \emph{Nano code} unchanged.}
\label{fig:rewrite}
\end{figure*}

Backed by the verifier, this firewall blocks three ways to cheat. First, agents \emph{cannot weaken checks}. Tests and baselines stay frozen under the verifier's sole control: neither the author nor the controller can edit or skip a frozen check, diagnostic subsets never count for delivery, and only the user can authorize new checks.

Second, agents \emph{cannot fake test results}. Checks execute in an isolated sandbox with a read-only filesystem and no network access by default, hiding the original checkout and job state while blocking imports of preinstalled copies of the target package. Each test run also injects two hidden verifier-owned \emph{sentinel} tests, one required to pass and one required to fail; the verifier rejects any run in which the failing sentinel passes, a sentinel disappears, or production code accesses test-runner internals.

Third, agents \emph{cannot deliver untested edits}. Every verification pass is bound to the tested files' exact content hashes, so any subsequent edit, even to shrink code size, invalidates the pass and requires a full retest before delivery.

\subsection{Freezing Behavior Checks and Verification}\label{sec:checks}

Existing test suites rarely suffice for a full rewrite: tests may be flaky, leave selected features uncovered, or import internal helpers that a new implementation drops. \textbf{Freeze checks} therefore filters, strengthens and adapts tests on the original code before freezing them (\cref{fig:firewall}a).

First, \nanolize{} adapts existing checks onto public behavior and records the \emph{baseline}. It retains checks that already target public interfaces, adapts tests that touch internal helpers or excluded features onto public entry points, and marks assertions on purely descriptive comments or docstrings as unverified. Repeated runs on the original repository record a stable baseline and filter out flaky checks.

To verify that the suite detects broken features, \nanolize{} temporarily disables (\emph{knocks out}) each selected capability leaf in an isolated copy of the original repository via automated fault instrumentation across interpreted and compiled languages, then reruns the related checks. When a knock-out goes undetected, the \emph{test designer} adds public-interface tests whose expected outputs are captured on the original repository; each addition is accepted only after passing repeated stability runs and catching the knock-out.

\begin{figure*}[t]
\centering
\includegraphics[width=\linewidth]{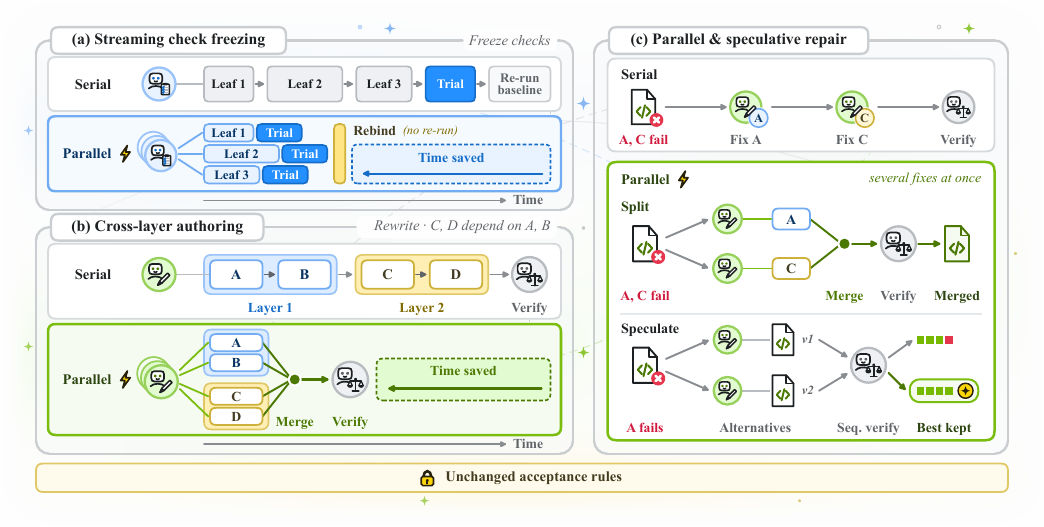}
\caption{\textbf{Within-stage parallelism in \nanolize{}.} Each panel contrasts sequential execution (\emph{Serial}) with parallel execution (\emph{Parallel}) under unchanged acceptance rules. (a)~\emph{Streaming check freezing} validates each leaf's tests as soon as its test designer finishes and rebinds the recorded baseline without rerunning checks when the capability set is unchanged. (b)~\emph{Cross-layer authoring} writes dependent capability layers (Layer~1: $A, B$; Layer~2: $C, D$) concurrently before merging and verifying. (c)~\emph{Parallel \& speculative repair} either fixes independent scope failures concurrently before a single check (\emph{Split}) or explores alternative fixes for the same failure and keeps the best verified version (\emph{Speculate}).}
\label{fig:parallel}
\end{figure*}

When optional performance checking is enabled, \nanolize{} also freezes speed checks from documented repository benchmarks and capability-level microbenchmarks validated with injected slowdowns. Once behavioral checks pass, it compares the original and rewritten implementations in interleaved rounds on the same machine.

During \textbf{Verify} (\cref{fig:firewall}c), the verifier runs all frozen checks on the candidate code and returns concise failure summaries (error types, failure locations in the new code and truncated assertion diffs) while keeping test files hidden. Each repair screens failed and related checks before rerunning the full suite, up to a bounded repair limit. At termination, \nanolize{} selects the strongest saved version and assigns one of three statuses: \emph{Succeeded} when every frozen check passes without unverified items; \emph{Completed with gaps} when all executed checks pass but verification gaps remain (such as skipped flaky original tests or unresolved speed checks); and \emph{Delivered with failures} when behavior check failures remain.

\subsection{Specification-Driven Rewriting}\label{sec:rewrite}

On the writing side of the firewall, the author implements the nano repository from the behavioral specification in an empty workspace, reorganizing modules and functions freely around the selected capabilities (\cref{fig:rewrite}b). The specification fixes public interfaces, type signatures, configuration defaults, CLI flags and observable behavior (\cref{fig:rewrite}a), flagging details left open by static analysis while leaving internal file layout and helper names unconstrained. For larger repositories, \nanolize{} partitions selected capabilities into dependency-ordered scopes: by default, independent scopes within each dependency layer are written concurrently layer by layer before merging, while optional cross-layer authoring is supported in parallel mode (\cref{sec:parallel}).

The specification lists the \emph{whitelisted files} (\cref{fig:rewrite}a,b), such as literal data tables, hand-tuned GPU or device kernels, toolchain configurations and user-specified paths. Whitelisted files pass directly into the nano repository, and the verifier statically checks module imports and exports between rewritten and whitelisted code.

Structural simplification occurs in the initial rewrite without post-hoc compression passes, and repairs always prioritize behavioral and performance correctness over the soft size target without dropping selected features. Guided by a shared set of authoring rules, the author consolidates duplicate logic, preserves public signatures, diagnostics and runtime-read strings, and omits redundant prose comments beyond brief notes on non-obvious contracts.

\subsection{The Parallel Option}\label{sec:parallel}

Beyond the cross-stage concurrency of \textbf{Freeze checks} and \textbf{Rewrite} (\cref{sec:framework}) and the default same-layer concurrency across capability scopes (\cref{sec:rewrite}), \nanolize{} provides an optional \emph{parallel mode} targeting three within-stage bottlenecks: check freezing, initial authoring and repair (\cref{fig:parallel}).

In \textbf{Freeze checks} (\cref{fig:parallel}a), sequential execution designs leaf tests one after another and re-executes the baseline suite at the end. Parallel mode instead \emph{streams} validation: each capability leaf's stability and knock-out checks run immediately once its test designer finishes while remaining leaves continue in parallel, and when the retained capability set is unchanged, \nanolize{} rebinds the recorded baseline directly instead of rerunning it.

For \textbf{Rewrite} (\cref{fig:parallel}b), even layer-by-layer authoring waits for foundational capabilities (Layer~1) before starting dependent ones (Layer~2). Parallel mode removes this barrier via \emph{cross-layer authoring}: because the behavioral specification fixes public interfaces and each author has read-only access to the original source of upstream dependencies (\cref{sec:firewall}), scopes across all dependency layers are written concurrently in isolated workspaces and merged into a single candidate before \textbf{Verify}.

To accelerate repair (\cref{fig:parallel}c), parallel mode offers two alternatives to one author fixing every failure in turn. Each counts as one step toward the repair limit (\cref{sec:checks}). When failures fall in disjoint capability scopes, \emph{split repair} assigns concurrent authors to the failing scopes and verifies their merged changes together; for coupled or stubborn failures, \emph{speculative repair} has multiple authors explore alternative fixes in parallel, evaluates each candidate against the frozen suite, and retains the strongest version.

All three stages retain the same verification and acceptance criteria (\cref{fig:parallel}, bottom): parallel mode trades extra agent tokens for shorter wall time without relaxing any check.

\section{Experiments}\label{sec:experiments}

We evaluate \nanolize{} across 23 open-source repositories in seven programming languages, measuring code-size reduction, frozen behavior-check pass rates, cost and wall-clock time across full-repository and feature-selected rewrites (\cref{sec:main_results}). We also evaluate downstream coding-agent token cost (\cref{sec:eval_tasks}) and analyze structural and safety improvements inside rewritten repositories (\cref{sec:code_analysis}).

\begin{figure*}[!t]
\centering
\includegraphics[width=\linewidth]{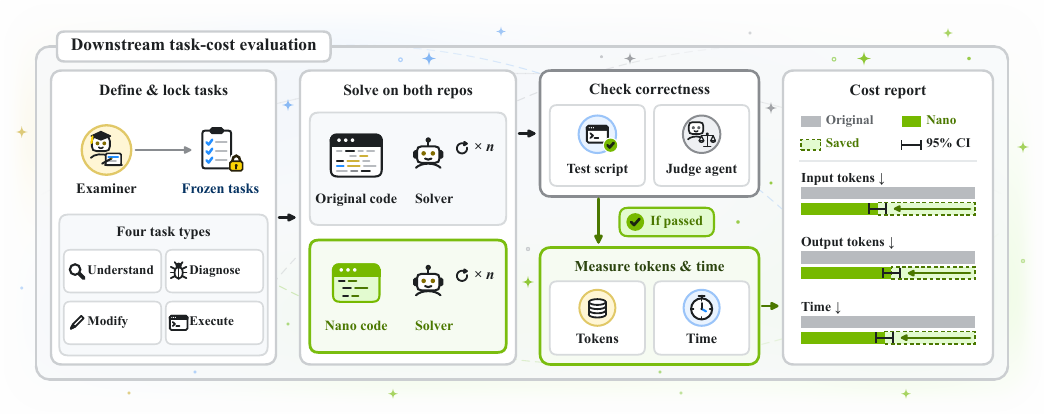}
\caption{\textbf{Downstream task-cost evaluation.} Outside the rewriting pipeline, frozen tasks across four engineering categories are solved repeatedly ($\times n$) in isolated snapshots of the original and nano repositories; hidden test scripts and a judge agent check task correctness after the solver finishes, and passed runs proceed to token and runtime measurement summarized in the cost report with 95\% confidence intervals.}
\label{fig:task}
\end{figure*}

\subsection{Experimental Setup}\label{sec:exp_setup}

\textbf{Repositories.}
The 23 repositories span Python, C, C++, Rust, Go, JavaScript and TypeScript across two complementary settings. First, a controlled full-repository comparison against native \emph{Goal mode} covers nine Python repositories (\cref{tab:goal_mode_parallel}): \texttt{tomli} (TOML parsing), \texttt{python-\allowbreak dotenv} (environment configuration), \texttt{bidict} (bidirectional mappings), \texttt{tqdm} (progress bars), \texttt{more-\allowbreak itertools} (iterator combinators), \texttt{packaging} (packaging specifications), \texttt{requests} (HTTP), \texttt{click} (command-line interfaces) and full-repository Detectron2 (object detection and segmentation~\cite{wu2019detectron2}). Second, a broader multi-language and feature-selected evaluation covers 14 additional repositories spanning distributed training, 3D reconstruction, LLM quantization, serving and inference, video generation, web UI frameworks, reverse engineering, compression, networking and developer utilities (\cref{tab:more-repositories}).

\textbf{Models and execution.}
In the controlled comparison (\cref{tab:goal_mode_parallel}), we compare \nanolize{} against native \emph{Goal mode}, a single-agent autonomous baseline instructed to simplify the repository directly in one long-horizon run without \nanolize{}'s verification firewall or behavioral specification. Both methods are asked to reduce each repository's size while retaining its full public feature set, using Claude Fable 5.2 on all nine repositories.

\textbf{Pipeline metrics.}
For each run, we report percentage change in code size (measured in tokens), passing frozen behavior checks, cost and wall-clock time. Code-size change is measured across source and configuration files in \cref{tab:goal_mode_parallel} and across source files in \cref{tab:more-repositories}, excluding whitelisted files from both numerator and denominator and omitting tests (including embedded unit tests). On feature-selected rewrites, the original count includes unselected features, capturing the combined reduction from rewriting and feature selection. Summary rows report unweighted per-repository means for size change, cost and time, and pooled totals for behavior checks.

\subsection{Downstream Task-Cost Evaluation}\label{sec:eval_tasks}

To test whether compact rewrites lower downstream agent cost, we evaluate coding agents on frozen tasks across the original and rewritten repositories (\cref{fig:task}). An isolated \emph{examiner} defines tasks from the reference repository across four categories: \emph{understand} (predict outputs for unseen inputs with source evidence), \emph{diagnose} (reproduce a fault and identify its cause), \emph{modify} (implement a targeted change without regressions) and \emph{execute} (run the project end to end in a clean environment).

Each task is solved repeatedly in clean snapshots of both repositories under identical model and runner settings, with Git history and acceptance checks hidden; modified tests are restored before grading via deterministic test scripts (\emph{modify}, \emph{execute}) and a rubric-based \emph{judge} agent (\emph{understand}, \emph{diagnose}). Across passed runs, token usage and runtime are aggregated via geometric means and compared as \texttt{nano / original} ratios with 95\% Welch $t$ confidence intervals on log-transformed counts. On Detectron2, coding agents working on the rewritten repository spent 36.5\% fewer tokens to understand the code and 35.1\% fewer to run it end to end than on the original repository.

\begin{table*}[!t]
\centering
\caption{\textbf{Full-repository rewrites of nine open-source repositories with \nanolize{} and native Goal mode.} Code Size~$\Delta$ is the percentage change in source and configuration tokens, excluding whitelist files and non-code files. The summary row averages code-size change, cost and time per repository and pools behavior check counts. 
}
\label{tab:goal_mode_parallel}
\colorlet{noMarkInk}{DeepRed}
\colorlet{noMarkFill}{DeepRed!12}
\begin{nvtablebox}
\centering
\footnotesize
\renewcommand{\arraystretch}{1.24}
\setlength{\tabcolsep}{2.8pt}
\resizebox{\linewidth}{!}{%
\begin{tabular}{llrrrrrrrr}
\rowcolor{tblhead}
\multicolumn{2}{l}{\textcolor{tblink}{\textbf{Repository}}} &
\multicolumn{2}{c}{\textcolor{tblink}{\textbf{Code Size $\Delta$}}} &
\multicolumn{2}{c}{\textcolor{tblink}{\textbf{Behavior checks}}} &
\multicolumn{2}{c}{\textcolor{tblink}{\textbf{Cost (USD)}}} &
\multicolumn{2}{c}{\textcolor{tblink}{\textbf{Wall Time}}} \\
\cmidrule(r){1-2}\cmidrule(lr){3-4}\cmidrule(lr){5-6}\cmidrule(lr){7-8}\cmidrule(l){9-10}
\rowcolor{tblhead}
\textcolor{tblink}{\textbf{Name}} & \textcolor{tblink}{\textbf{Domain}} &
\textcolor{tblink}{\nanolize{}} & \textcolor{tblink}{\textbf{Goal mode}} &
\textcolor{tblink}{\nanolize{}} & \textcolor{tblink}{\textbf{Goal mode}} &
\textcolor{tblink}{\nanolize{}} & \textcolor{tblink}{\textbf{Goal mode}} &
\textcolor{tblink}{\nanolize{}} & \textcolor{tblink}{\textbf{Goal mode}} \\
\midrule
\texttt{bidict} & \domtxt{Bi-mappings} & $\mathbf{-51.7\%}$ & $-43.1\%$ & 53/53\,\yes & 49/49\,\yes & \textbf{80.15} & 126.34 & \textbf{42min} & 5h 37min \\
\rowcolor{tblzebra}
\texttt{click} & \domtxt{CLI toolkit} & $-39.1\%$ & $\mathbf{-45.0\%}$ & 102/102\,\yes & 118/118\,\yes & \textbf{101.96} & 326.21 & \textbf{57min} & 4h 56min \\
\texttt{more-itertools} & \domtxt{Iter.\ utils} & $\mathbf{-59.2\%}$ & $-45.4\%$ & 10/10\,\yes & \textcolor{DeepRed}{\textbf{8/9}\,\no} & \textbf{57.24} & 75.52 & \textbf{1h 26min} & 1h 39min \\
\rowcolor{tblzebra}
\texttt{packaging} & \domtxt{Pkg.\ specs} & $\mathbf{-47.5\%}$ & $-38.1\%$ & 123/123\,\yes & \textcolor{DeepRed}{\textbf{109/117}\,\no} & \textbf{158.83} & 422.03 & \textbf{1h 35min} & 5h 0min \\
\texttt{python-dotenv} & \domtxt{Env.\ config} & $\mathbf{-48.2\%}$ & $-23.3\%$ & 10/10\,\yes & 12/12\,\yes & \textbf{21.61} & 66.22 & \textbf{30min} & 3h 28min \\
\rowcolor{tblzebra}
\texttt{requests} & \domtxt{HTTP client} & $-40.1\%$ & $\mathbf{-40.5\%}$ & 101/101\,\yes & 29/29\,\yes & \textbf{121.69} & 243.50 & \textbf{1h 16min} & 9h 15min \\
\texttt{tomli} & \domtxt{TOML parser} & $\mathbf{-46.7\%}$ & $-40.2\%$ & 17/17\,\yes & 22/22\,\yes & \textbf{34.70} & 41.91 & \textbf{30min} & 1h 51min \\
\rowcolor{tblzebra}
\texttt{tqdm} & \domtxt{Progress CLI} & $\mathbf{-39.5\%}$ & $-28.1\%$ & 77/77\,\yes & \textcolor{DeepRed}{\textbf{92/98}\,\no} & \textbf{96.70} & 226.43 & \textbf{59min} & 4h 54min \\
\texttt{Detectron2} & \domtxt{Vision} & $-36.0\%$ & $\mathbf{-42.7\%}$ & 222/222\,\yes & \textcolor{DeepRed}{\textbf{264/268}\,\no} & \textbf{468.85} & 573.55 & \textbf{3h 20min} & 12h 28min \\
\midrule
\rowcolor{rowhi}
\textbf{Mean (9 Repositories)} & \na & $\mathbf{-45.3\%}$ & $-38.5\%$ & \textbf{715/715} & 703/722 & \textbf{126.86} & 233.52 & \textbf{1h 15min} & 5h 28min \\
\end{tabular}%
}
\end{nvtablebox}
\end{table*}

\subsection{Main Rewriting Results}\label{sec:main_results}

\textbf{Full-repository rewrites across nine repositories.}
\Cref{tab:goal_mode_parallel} compares full-repository rewrites across nine Python repositories. \nanolize{} shrinks every repository by 36.0\% to 59.2\% (45.3\% on average) while passing all 715 frozen behavior checks, averaging \$126.86 and 1h~15min per repository. By contrast, single-agent Goal mode achieves a smaller mean reduction (38.5\%), fails behavior checks on four of the nine repositories (703/722 overall), and requires nearly twice the cost (\$233.52) and over four times the wall-clock time (5h~28min). \nanolize{} uses its frozen checks inside the repair loop, whereas Goal mode is evaluated on its frozen check suite after delivery.

\begin{table*}[!t]
\centering
\caption{\textbf{\nanolize{} across 14 additional open-source repositories in seven languages.} In the Features column, \emph{All} retains the full feature set and \emph{Selected} retains a chosen subset (where $\Delta$ reflects both rewriting and dropping unselected features). Code Size~$\Delta$ is the percentage change in source tokens, excluding whitelisted files and tests.}
\label{tab:more-repositories}
\colorlet{noMarkInk}{DeepRed}
\colorlet{noMarkFill}{DeepRed!12}
\begin{nvtablebox}
\centering
\footnotesize
\renewcommand{\arraystretch}{1.24}
\begingroup
\sbox0{\footnotesize\setlength{\tabcolsep}{0pt}%
\begin{tabular}{llllcccc}
\textbf{Mean (14 Repositories)} & \domtxt{Reverse engineering} & TypeScript & \textbf{Features} & \textbf{Code Size $\Delta$} & \textbf{Behavior checks} & \textbf{Cost (USD)} & \textbf{Wall Time}
\end{tabular}}%
\setlength{\tabcolsep}{\dimexpr(\linewidth-\wd0)/16\relax}%
\sbox0{$\mathbf{-99.2\%}$}\edef\tTwoSzW{\the\wd0}%
\sbox0{153/153\,\yes}\edef\tTwoChkW{\the\wd0}%
\sbox0{\textbf{464.25}}\edef\tTwoCostW{\the\wd0}%
\sbox0{9h 29min}\edef\tTwoTimeW{\the\wd0}%
\newcommand{\tTwoSz}[1]{\makebox[\tTwoSzW][r]{#1}}%
\newcommand{\tTwoChk}[1]{\makebox[\tTwoChkW][r]{#1}}%
\newcommand{\tTwoCost}[1]{\makebox[\tTwoCostW][r]{#1}}%
\newcommand{\tTwoTime}[1]{\makebox[\tTwoTimeW][r]{#1}}%
\begin{tabular}{llllcccc}
\rowcolor{tblhead}
\textcolor{tblink}{\textbf{Repository}} & \textcolor{tblink}{\textbf{Domain}} & \textcolor{tblink}{\textbf{Language}} &
\textcolor{tblink}{\textbf{Features}} & \textcolor{tblink}{\textbf{Code Size $\Delta$}} & \textcolor{tblink}{\textbf{Behavior checks}} &
\textcolor{tblink}{\textbf{Cost (USD)}} & \textcolor{tblink}{\textbf{Wall Time}} \\
\midrule
\texttt{accelerate} & \domtxt{Distributed training} & Python & All & \tTwoSz{$-42.5\%$} & \tTwoChk{153/153\,\yes} & \tTwoCost{274.04} & \tTwoTime{2h 23min} \\
\rowcolor{tblzebra}
\texttt{DeepInfer} & \domtxt{LLM serving} & Python & All & \tTwoSz{$-19.8\%$} & \tTwoChk{47/47\,\yes} & \tTwoCost{304.59} & \tTwoTime{2h 10min} \\
\texttt{httparse} & \domtxt{HTTP parsing} & Rust & All & \tTwoSz{$-45.7\%$} & \tTwoChk{22/22\,\yes} & \tTwoCost{58.73} & \tTwoTime{56min} \\
\rowcolor{tblzebra}
\texttt{llm-awq} & \domtxt{LLM quantization} & Python & All & \tTwoSz{$-50.1\%$} & \tTwoChk{35/35\,\yes} & \tTwoCost{67.15} & \tTwoTime{3h 19min} \\
\texttt{nerfstudio} & \domtxt{3D reconstruction} & Python & All & \tTwoSz{$-48.5\%$} & \tTwoChk{28/28\,\yes} & \tTwoCost{68.69} & \tTwoTime{3h 20min} \\
\rowcolor{tblzebra}
\texttt{superjson} & \domtxt{Serialization} & TypeScript & All & \tTwoSz{$-31.4\%$} & \tTwoChk{10/10\,\yes} & \tTwoCost{67.66} & \tTwoTime{2h 23min} \\
\texttt{uuid} & \domtxt{Identifiers} & Go & All & \tTwoSz{$-62.0\%$} & \tTwoChk{53/53\,\yes} & \tTwoCost{70.58} & \tTwoTime{1h 23min} \\
\rowcolor{tblzebra}
\texttt{antfu/utils} & \domtxt{Utilities} & TypeScript & Selected & \tTwoSz{$-47.6\%$} & \tTwoChk{18/18\,\yes} & \tTwoCost{35.43} & \tTwoTime{38min} \\
\texttt{llama.cpp} & \domtxt{LLM inference} & C++ & Selected & \tTwoSz{$-94.8\%$} & \tTwoChk{104/104\,\yes} & \tTwoCost{437.60} & \tTwoTime{4h 4min} \\
\rowcolor{tblzebra}
\texttt{LongLive} & \domtxt{Video generation} & Python & Selected & \tTwoSz{$-72.3\%$} & \tTwoChk{36/36\,\yes} & \tTwoCost{140.00} & \tTwoTime{5h 59min} \\
\texttt{lz4} & \domtxt{Compression} & C & Selected & \tTwoSz{$-60.7\%$} & \tTwoChk{31/31\,\yes} & \tTwoCost{118.42} & \tTwoTime{1h 34min} \\
\rowcolor{tblzebra}
\texttt{nanoid} & \domtxt{ID generation} & JavaScript & Selected & \tTwoSz{$-62.4\%$} & \tTwoChk{6/6\,\yes} & \tTwoCost{41.12} & \tTwoTime{1h 9min} \\
\texttt{rea} & \domtxt{Reverse engineering} & TypeScript & Selected & \tTwoSz{$-99.2\%$} & \tTwoChk{8/8\,\yes} & \tTwoCost{214.67} & \tTwoTime{6h 3min} \\
\rowcolor{tblzebra}
\texttt{React} & \domtxt{Web UI} & JavaScript & Selected & \tTwoSz{$-85.6\%$} & \tTwoChk{52/52\,\yes} & \tTwoCost{464.25} & \tTwoTime{9h 29min} \\
\midrule
\rowcolor{rowhi}
\textbf{Mean (14 Repositories)} & \na & \na & \na & \tTwoSz{$\mathbf{-58.8\%}$} & \makebox[\tTwoChkW][c]{\textbf{603/603}} & \tTwoCost{\textbf{168.78}} & \tTwoTime{\textbf{3h 12min}} \\
\end{tabular}
\endgroup
\end{nvtablebox}
\end{table*}

\textbf{Further repositories and languages.}
\Cref{tab:more-repositories} extends the evaluation to 14 additional repositories across seven languages, covering seven full-feature rewrites and seven feature-selected rewrites. The full-feature rewrites reduce source tokens by 19.8\% to 62.0\% (such as 42.5\% on \texttt{accelerate}, passing 153/153 checks in 2h~23min at \$274.04), while the feature-selected rewrites reduce source tokens by 47.6\% to 99.2\%, including 94.8\% on \texttt{llama.cpp}, 85.6\% on \texttt{React} and 72.3\% on \texttt{LongLive}. Across all 14 repositories, source tokens fall by 58.8\% on average with all 603 frozen behavior checks passing, at a mean cost of \$168.78 and 3h~12min per repository.

\subsection{Analysis of Rewritten Code}\label{sec:code_analysis}

\begin{figure*}[!t]
\centering
\includegraphics[width=\linewidth]{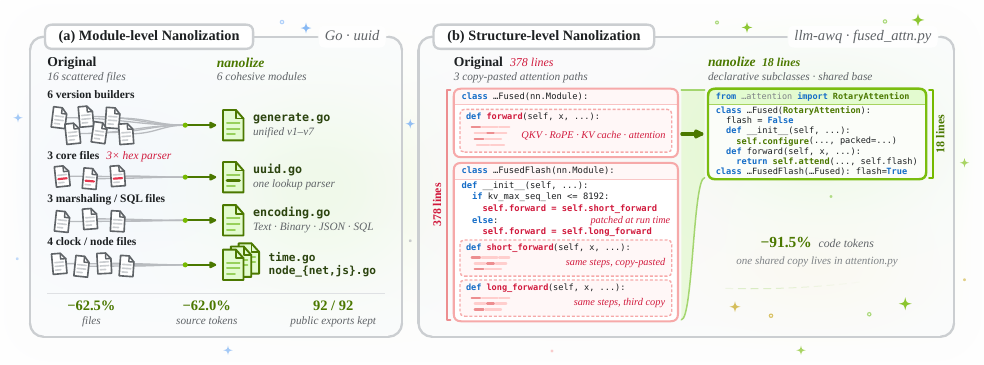}
\caption{\textbf{Module- and structure-level nanolization in rewritten repositories.} \textbf{(a)} Rewriting from behavioral specifications reorganizes 16 scattered legacy files in Go \texttt{uuid} into six cohesive modules while preserving all 92 public exports. \textbf{(b)} In Python \texttt{llm-awq} (\texttt{fused\_attn.py}), three copy-pasted 5D attention paths and runtime \texttt{self.forward} monkey-patching across 378 lines collapse into 18 declarative lines over a shared \texttt{RotaryAttention} base.}\label{fig:code_analysis}
\end{figure*}

To examine what changes inside a rewritten repository, we inspect representative examples across module layout, class structure (\cref{fig:code_analysis}) and static code safety (\cref{tab:safety_audit}).

\textbf{Module-level nanolization (\cref{fig:code_analysis}a).}
Rewriting in a clean workspace reorganizes historical file splits and cross-file glue while keeping public entry points intact. On Go \texttt{uuid}, \nanolize{} consolidates 16 scattered files (six version constructors, three core files with duplicated hex parsers, three marshaling helpers and four clock or node files) into six cohesive modules ($-62.5\%$ files, $-62.0\%$ source tokens) while preserving all 92 public exports. The same pattern folds four registry files into a single \texttt{Map}-backed module in \texttt{superjson} ($-33.3\%$ internal import edges) and merges 17 DensePose files into two in \texttt{Detectron2}.

\textbf{Structure-level nanolization (\cref{fig:code_analysis}b).}
Rewriting from behavioral specifications consolidates duplicated class hierarchies and imperative dispatch logic. In \texttt{llm-awq} (\texttt{fused\_attn.py}), the original repeats 5D KV-cache layout, rotary embeddings and single-query attention across three forward paths (378 lines), overriding \texttt{self.forward} at runtime according to sequence length. \nanolize{} factors out a shared \texttt{RotaryAttention} base and expresses both fused-attention variants in 18 declarative lines ($-91.5\%$ code tokens). Similarly, \texttt{React} replaces 11 hand-unrolled 24-method Hook dispatchers with a single factory ($1{,}368 \rightarrow 225$ lines).

\begin{table*}[t]
\centering
\caption{\textbf{Static code-safety improvements in rewritten repositories.} Specification-driven rewrites tighten memory, type and concurrency safety ($^{\dagger}$counted across rewritten \texttt{httparse} source files, excluding carried SIMD and tests).}
\label{tab:safety_audit}
\begin{nvtablebox}
\centering
\footnotesize
\renewcommand{\arraystretch}{1.28}
\setlength{\tabcolsep}{4.8pt}
\resizebox{\linewidth}{!}{%
\begin{tabular}{llllrrr}
\rowcolor{tblhead}
\textcolor{tblink}{\textbf{Safety aspect}} &
\textcolor{tblink}{\textbf{Repository}} &
\textcolor{tblink}{\textbf{Rewrite improvement}} &
\textcolor{tblink}{\textbf{Static safety metric}} &
\textcolor{tblink}{\textbf{Orig.}} &
\textcolor{tblink}{\textbf{\nanolize{}}} &
\textcolor{tblink}{\textbf{Change}} \\
\midrule
Memory safety & \texttt{httparse} \domtxt{(Rust)}$^{\dagger}$ & \domtxt{Slice matching replaces raw pointer offsets} & \texttt{unsafe} blocks & 43 & \textbf{25} & \goodnum{$-$41.9\%} \\
\rowcolor{tblzebra}
 & & \domtxt{Explicit \texttt{SAFETY} notes on remaining blocks} & Undocumented \texttt{unsafe} blocks & 12 & \textbf{0} & \goodnum{$-$100.0\%} \\
Type \& input & \texttt{antfu/utils} \domtxt{(TS)} & \domtxt{Typed, side-effect-free merge (no mutation)} & Suppressed type errors & 18 & \textbf{2} & \goodnum{$-$88.9\%} \\
\rowcolor{tblzebra}
 & \texttt{superjson} \domtxt{(TS)} & \domtxt{Typed \texttt{Map} registry; prototype-pollution guard} & Untyped \texttt{any} casts & 5 & \textbf{1} & \goodnum{$-$80.0\%} \\
Concurrency & \texttt{uuid} \domtxt{(Go)} & \domtxt{Acquires lock before scheduling \texttt{defer} unlock} & Unlock-before-lock sites & 8 & \textbf{0} & \goodnum{$-$100.0\%} \\
\end{tabular}%
}
\end{nvtablebox}
\end{table*}

\textbf{Preserving and tightening code safety (\cref{tab:safety_audit}).}
Replacing legacy workarounds from clean specifications also tightens memory, type and concurrency safety alongside code reduction. In Rust \texttt{httparse}, substituting bounds-checked slice matching for raw pointer arithmetic reduces \texttt{unsafe} blocks in rewritten files by 41.9\% (43 to 25) and eliminates all 12 undocumented \texttt{unsafe} blocks. In TypeScript, \texttt{antfu/utils} removes in-place mutation of caller input arrays and cuts compiler type-check suppressions in the selected source files from 18 to 2 ($-88.9\%$), while \texttt{superjson} reduces untyped casts from 5 to 1 and adds explicit prototype-pollution key filtering. In Go \texttt{uuid}, all eight functions that originally scheduled mutex unlock before acquiring the lock are standardized to acquire the lock first (8 to 0).

\section{Related Work}\label{sec:related}

\subsection{Coding Agents and Repository-Level Rewriting}

On SWE-bench~\cite{jimenez2024swebench}, Agentless localizes defects and patches existing files~\cite{xia2024agentless}. Commit0 asks agents to rebuild function bodies from documentation and visible tests~\cite{zhao2025commit0}. ZeroRepo plans capabilities and dependencies before generation~\cite{luo2026rpg}, while RepoGenesis evaluates generation from README specifications~\cite{peng2026repogenesis}. Migration targets version and API changes~\cite{liu2025migrationbench,nikolov2025migrations}. AlphaTrans translates Java repositories into Python one fragment at a time~\cite{ibrahimzada2025alphatrans}, while Syzygy translates C code and tests into Rust in dependency order~\cite{shetty2024syzygy}. Cross-language translation can introduce semantic errors~\cite{pan2024losttranslation}, motivating checks such as VERT's comparison with a WebAssembly reference~\cite{yang2025vert}.

Within a language, refactoring benchmarks test multi-file edits~\cite{gautam2025refactorbench,thillen2026codetaste}, and debloating tools prune code using execution traces or generated tests~\cite{qian2019razor,lin2025leader}. The hand-written GPT implementations minGPT and nanoGPT illustrate how compactly a working language model can be expressed~\cite{karpathy2020mingpt,karpathy2022nanogpt}. As \cref{tab:paradigms} shows, \nanolize{} builds a fresh implementation in the original language from a specification of selected behavior. The author can change module boundaries while the acceptance tests stay hidden.

\begin{table*}[!t]
\centering
\caption{\textbf{Comparison of \nanolize{} with related repository-transformation paradigms.} The four middle columns indicate whether a method runs automatically without manual authoring (\emph{Automated}), builds a new module layout from scratch rather than editing files in place (\emph{Fresh layout}), supports keeping only user-selected capabilities (\emph{Feature selection}), and isolates code generation from test files (\emph{Test firewall}); \yes\ denotes support, \no\ absence, and \na\ not applicable.}
\label{tab:paradigms}
\begin{nvtablebox}
\centering
\footnotesize
\renewcommand{\arraystretch}{1.28}
\arrayrulecolor{tblrule}
\setlength{\tabcolsep}{4.6pt}
\resizebox{\linewidth}{!}{%
\begin{tabular}{llccccl}
\rowcolor{tblhead}
\textcolor{tblink}{\textbf{Paradigm}} & \textcolor{tblink}{\textbf{Input $\rightarrow$ Output}} & \textcolor{tblink}{\textbf{Automated}} & \textcolor{tblink}{\textbf{Fresh layout}} & \textcolor{tblink}{\textbf{Feature selection}} & \textcolor{tblink}{\textbf{Test firewall}} & \textcolor{tblink}{\textbf{Primary goal}} \\
\midrule
Issue resolution~\cite{yang2024sweagent,wang2025openhands} & \domtxt{Orig.\ repo $\rightarrow$ Patched repo} & \yes & \no & \no & \no & \domtxt{Fix localized defects} \\
\rowcolor{tblzebra}
In-place refactoring~\cite{fowler2018refactoring,thillen2026codetaste} & \domtxt{Orig.\ repo $\rightarrow$ Refactored repo} & \yes & \no & \no & \no & \domtxt{Code maintainability} \\
Software debloating~\cite{heo2018chisel,lin2025leader} & \domtxt{Orig.\ repo $\rightarrow$ Pruned repo} & \yes & \no & \yes & \no & \domtxt{Smaller binary \& surface} \\
\rowcolor{tblzebra}
Repo translation~\cite{ibrahimzada2025alphatrans,shetty2024syzygy} & \domtxt{Orig.\ repo $\rightarrow$ New-lang.\ repo} & \yes & \yes & \no & \no & \domtxt{Cross-language port} \\
Spec-to-repo generation~\cite{zhao2025commit0,luo2026rpg} & \domtxt{Spec + tests $\rightarrow$ New library} & \yes & \yes & \no & \no & \domtxt{Implement visible spec} \\
\rowcolor{tblzebra}
Minimal rewrites~\cite{karpathy2020mingpt,karpathy2022nanogpt} & \domtxt{Human design $\rightarrow$ Nano repo} & \no & \yes & \yes & \na & \domtxt{Human clarity \& study} \\
\midrule
\rowcolor{rowhi}
\textcolor{stggreenink}{\textbf{\nanolize{} (ours)}} & \textcolor{stggreenink}{\textbf{Orig.\ repo $\rightarrow$ Nano repo}} & \yes & \yes & \yes & \yes & \textcolor{stggreenink}{\textbf{Lower token cost}} \\
\end{tabular}%
}
\arrayrulecolor{black}
\end{nvtablebox}
\end{table*}

\subsection{Behavioral and Trustworthy Verification}

Inferred invariants and postconditions identify properties to check~\cite{ernst2007daikon,endres2024nl2postcond}. Generated tests and additional inputs can expose faults missed by an existing suite~\cite{lemieux2023codamosa,alshahwan2024testgen,liu2023evalplus}. Differential testing compares implementations on shared inputs~\cite{mckeeman1998differential}, and mutation testing asks whether checks detect injected faults~\cite{jia2011mutation}. We disable each selected capability on the original and check whether the suite detects the loss. If the checks still pass, the test designer adds public-interface cases before freezing the suite. A passing rewrite agrees with the original on the behaviors these checks exercise.

Agents may game tests~\cite{krakovna2020specification,baker2025misbehavior,zhong2025impossiblebench}, exploit benchmark hints~\cite{aleithan2024swebenchplus} or recall repository details~\cite{liang2026sweillusion}. Models can also misjudge equivalence when implementations differ structurally~\cite{wei2025equibench}. Our deterministic verifier runs the frozen checks. During repair, the author receives a summary of each failure while the test files stay hidden.

\subsection{Token Cost of Agents}

Kapoor et al.~\cite{kapoor2025agents} argue for evaluating inference cost alongside accuracy. On SWE-bench Verified, repeated file inspection accounts for substantial input-token use~\cite{bai2026spend}. LLMLingua prunes prompt tokens~\cite{jiang2023llmlingua}, while other methods remove stale trajectory steps, mask past tool observations or learn compression guidelines~\cite{xiao2026agentdiet,lindenbauer2025complexity,kang2026acon}. Other work builds reusable playbooks~\cite{zhang2026ace}, selects code for context~\cite{gauthier2023repomap,ouyang2025repograph,shi2025longcodezip} or optimizes agent harnesses~\cite{hu2025adas,zhang2025dgm,lee2026metaharness,liu2026solpi}. Classical complexity metrics estimate effort from static code~\cite{mccabe1976complexity,halstead1977elements,campbell2018cognitive}. A repository map can locate an entry point in either snapshot. Rewriting can also consolidate the wrappers an agent must trace after it finds that entry point. We measure token use on the same tasks with the model and runner held fixed (\cref{sec:eval_tasks}).

\section{Conclusion}\label{sec:conclusion}

\nanolize{} rewrites a repository from a behavioral specification of the features its users need. An independent verifier runs checks frozen on the original repository and hidden from the author. We evaluated 23 repositories in seven languages. In nine full-repository rewrites, source and configuration tokens fell by 45.3\% on average and all 715 frozen checks passed. Across 14 additional repositories, source tokens fell by 58.8\% on average and all 603 checks passed. In the seven feature-selected rewrites, savings come from simplifying retained code and omitting unselected features. On Detectron2, agents using the rewrite spent 36.5\% fewer tokens predicting outputs and 35.1\% fewer running the project end to end. When these savings cover the upfront cost of a rewrite depends on the frequency and mix of subsequent tasks.

\twocolumn[{%
\section*{\raisebox{1em}[0pt][0pt]{\hypertarget{paper-contributors}{}}Contributors}

\begingroup
\normalsize
\setlength{\tabcolsep}{4pt}
\newcommand{\contributoravatar}[2]{%
  \href{#1}{%
    \tikz[baseline=-0.5ex]{%
      \clip (0,0) circle[radius=6pt];
      \node[inner sep=0pt] at (0,0) {#2};%
    }}}
\begin{tabular}{*{4}{p{\dimexpr\linewidth/4-2\tabcolsep\relax}}}
\multicolumn{4}{@{}l}{\normalsize\textbf{Core Developers} (equal contribution)} \\[4pt]
\contributoravatar{https://github.com/yukang2017}{\includegraphics[width=12pt]{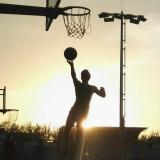}}\enspace Yukang~Chen\textsuperscript{1} &
\contributoravatar{https://github.com/WeianMao}{\includegraphics[width=12pt]{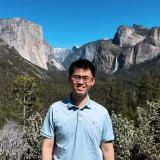}}\enspace Weian~Mao\textsuperscript{1,2} &
\contributoravatar{https://github.com/ggeeyyi}{\includegraphics[width=12pt]{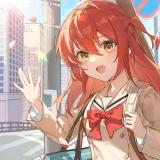}}\enspace Yi~Ge\textsuperscript{3} &
\contributoravatar{https://github.com/rentainhe}{\includegraphics[width=12pt]{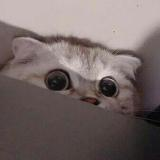}}\enspace Tianhe~Ren\textsuperscript{3}
\end{tabular}\par
\vspace{9pt}
\begin{tabular}{*{5}{p{\dimexpr\linewidth/5-2\tabcolsep\relax}}}
\multicolumn{5}{@{}l}{\normalsize\textbf{Additional Contributors}} \\[4pt]
\contributoravatar{https://github.com/Aaronhuang-778}{\includegraphics[width=12pt]{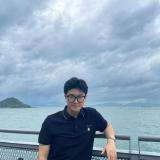}}\enspace Wei~Huang\textsuperscript{1} &
\contributoravatar{https://github.com/baihuaDaDa}{\includegraphics[width=12pt]{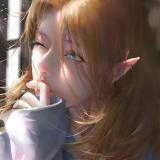}}\enspace Bohan~Zhang\textsuperscript{2} &
\contributoravatar{https://github.com/AndysonYs}{\includegraphics[width=12pt]{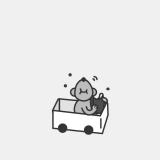}}\enspace Shuai~Yang\textsuperscript{1} &
\contributoravatar{https://github.com/lzqsd}{\includegraphics[width=12pt]{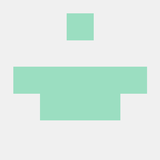}}\enspace Zhengqin~Li\textsuperscript{1} &
\contributoravatar{https://github.com/ShaoTengLiu}{\includegraphics[width=12pt]{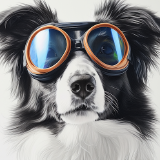}}\enspace Shaoteng~Liu\textsuperscript{4} \\[3pt]
\contributoravatar{https://github.com/zengarden}{\includegraphics[width=12pt]{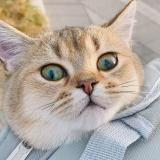}}\enspace Zeming~Li\textsuperscript{4} &
\contributoravatar{https://github.com/haotongl}{\includegraphics[width=12pt]{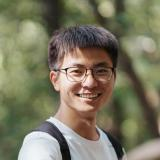}}\enspace Haotong~Lin\textsuperscript{4} &
\contributoravatar{https://xh-liu.github.io/}{\includegraphics[width=12pt]{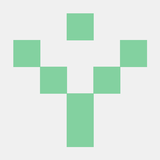}}\enspace Xihui~Liu\textsuperscript{3} &
\contributoravatar{https://xjqi.github.io/}{\includegraphics[width=12pt]{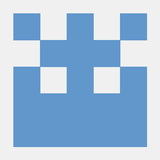}}\enspace Xiaojuan~Qi\textsuperscript{3} &
\contributoravatar{https://hanlab.mit.edu/songhan}{\includegraphics[width=12pt]{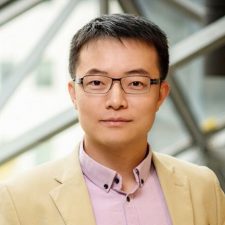}}\enspace Song~Han\textsuperscript{1,2}
\end{tabular}\par
\vspace{6pt}
\fontsize{8pt}{9.6pt}\selectfont
\noindent\hspace*{\tabcolsep}%
\textsuperscript{1}\,NVIDIA\qquad
\textsuperscript{2}\,MIT\qquad
\textsuperscript{3}\,HKU\qquad
\textsuperscript{4}\,Independent\par
\endgroup
\vspace*{12pt}
}]

{
  \bibliography{reference}
  \bibliographystyle{plain}
}


\end{document}